%% file: main.tex
\documentclass[letterpaper, journal]{IEEEtran}

\usepackage{amsmath,amssymb,amsfonts,bm}
\usepackage{dsfont} 
\usepackage{graphicx}
\graphicspath{{figures/}} 
\usepackage{xcolor}
\usepackage{tabularx} 
\newcolumntype{Y}{>{\centering\arraybackslash}X} 
\usepackage{multirow}
\usepackage{booktabs}
\usepackage{cite}
\usepackage{url}
\usepackage{algorithm}
\usepackage{algpseudocode}
\usepackage{tikz}
\usetikzlibrary{positioning,arrows.meta,backgrounds,fit,calc}
\usepackage{orcidlink}
\usepackage[subpreambles=false]{standalone}

\definecolor{ink}{HTML}{273746}
\definecolor{uLow}{HTML}{1B9E77}
\definecolor{uMid}{HTML}{E6AB02}
\definecolor{uHigh}{HTML}{D95F02}
\definecolor{coarseBg}{HTML}{EAF2FB}
\definecolor{coarseLn}{HTML}{9DC3EC}
\definecolor{fineBg}{HTML}{FDF1E6}
\definecolor{fineLn}{HTML}{F0C28E}
\definecolor{encBg}{HTML}{EEF6EE}
\definecolor{encLn}{HTML}{B7D8B7}
\definecolor{outBg}{HTML}{FFF3D6}
\definecolor{outLn}{HTML}{D9A300}
\definecolor{poseC}{HTML}{2E6FAC}
\definecolor{fineC}{HTML}{B4531A}
\definecolor{mapprin}{HTML}{E8F4EF}
\definecolor{mappt}{HTML}{F2F3F4}
\definecolor{locpt}{HTML}{EAF2FB}
\definecolor{ourstr}{HTML}{FFF3D6}

\newcommand{\method}{USGLoc}

\begin{document}

\title{\method{}: Uncertainty-Aware Visual Localization via 3D Evidential Semantic Gaussian Splatting}

\author{ 
Thanh Nguyen Canh\orcidlink{https://orcid.org/0000-0001-6332-1002},~\IEEEmembership{Graduate Student Member,~IEEE}, Xiem HoangVan\orcidlink{https://orcid.org/0000-0001-6332-1002} and Nak Young Chong\orcidlink{https://orcid.org/0000-0001-5736-0769},~\IEEEmembership{Senior Member,~IEEE} 
\thanks{Thanh Nguyen Canh, and Nak Young Chong are with the School of Information Science, Japan Advanced Institute of Science and Technology, Ishikawa, 923-1211, Japan. {\footnotesize \{thanhnc, haolan.z, nakyoung\}@jaist.ac.jp}; Nak Young Chong is also with the Department of Robotics, Hanyang University, Gyeonggi-do, 15588, Korea. {\footnotesize nychong@hanyang.ac.kr}}%
\thanks{Xiem HoangVan is with the University of Engineering and Technology, Vietnam National University, Hanoi, 10000, Vietnam.  {\footnotesize xiemhoang@vnu.edu.vn}}%
\thanks{Code and video are publicly available at \url{https://anonymous.4open.science/r/usgloc-E66E/}.}
}
\maketitle

\begin{abstract}
Visual localization should estimate both camera pose and its uncertainty to enable principled fusion in Bayesian state estimators. Recent semantic 3D Gaussian Splatting (3DGS) localizers achieve high accuracy but return only point estimates, while uncertainty-aware mapping approaches quantify map reliability without performing localization. We present \method{}, an evidential visual localizer that propagates map uncertainty throughout the localization pipeline and into the final pose estimate. \method{} represents the environment with an evidential semantic Gaussian map, where each Gaussian stores a Dempster--Shafer belief over open-vocabulary semantics together with an explicit vacuity mass encoding epistemic uncertainty. Query observations are embedded in the same evidential space. Vacuity guides 2D--3D semantic matching, transforming retrieval ambiguity into multiple pose hypotheses, and further regulates correspondence selection and rendering residuals during pose refinement. A tempered Laplace approximation estimates the covariance of each refined hypothesis, producing a Gaussian-mixture posterior on $\mathrm{SE}(3)$ that is reduced to a single Gaussian for downstream filtering. Without an external pose prior, \method{} achieves average localization errors of 0.83cm/0.26$^\circ$ on 7Scenes and 0.62cm/0.26$^\circ$ on 12Scenes. On the most confident queries in 7Scenes, \method{} attains 0.30cm positional error, outperforming a strong scene-coordinate baseline ranked by PnP covariance (0.46cm). These results demonstrate that leveraging semantic map uncertainty improves both localization accuracy and pose uncertainty estimation.
\end{abstract}

\begin{IEEEkeywords}
Visual Localization, 3D Gaussian Splatting, Evidential Learning, Dempster--Shafer Theory, Semantic Mapping, Pose Uncertainty Estimation, Bayesian State Estimation.
\end{IEEEkeywords}

\section{Introduction}

\IEEEPARstart{V}{isual} localization estimates the 6-DoF pose of a camera within a previously mapped scene
~\cite{sgloc,xuan2025survey, canh2026semantic}. In most robotic systems, however, visual localization serves as a measurement source within a Bayesian state estimator rather than as an end in itself. Filters such as the EKF and UKF fuse visual poses with inertial and other sensor measurements, and their performance depends critically on the accuracy of the associated uncertainty estimate. Without a pose covariance, the filter must assume a fixed measurement noise model that cannot reflect changing localization conditions caused by ambiguity, occlusion, scene changes, or weak texture. Visual localization should therefore estimate not only camera pose but also a calibrated distribution over pose, enabling principled sensor fusion and more reliable state estimation.

Feature-based pipelines match 2D keypoints~\cite{superpoint} to a 3D model and solve the Perspective-$n$-Point (PnP) problem within RANSAC. Absolute pose regression (APR)~\cite{posenet,marepo} predicts the pose directly from the image, while scene coordinate regression (SCR)~\cite{dsacstar,ace} predicts 2D--3D correspondences from which RANSAC recovers the pose. 3D Gaussian Splatting (3DGS)~\cite{kerbl3dgs} introduced a scene representation that supports photorealistic rendering in real time. Building on this representation, 3DGS localizers refine camera poses by inverting the renderer or matching against rendered views~\cite{icomma,gsplatloc,gscpr,stdloc}. Semantic variants seek greater robustness. SGLoc~\cite{sgloc} retrieves a coarse pose by aligning scene-level semantic descriptors of the image and the map, while Chu and Kim~\cite{chukim} use a language model to select ``stable'' objects for a robust submap. Despite their accuracy, these methods share two limitations. They return a single pose and \emph{say nothing about its reliability}, and they handle scene change implicitly or by hard object selection, which cannot express graded confidence.

\begin{figure}[t]
\centering
\includegraphics[width=\columnwidth]{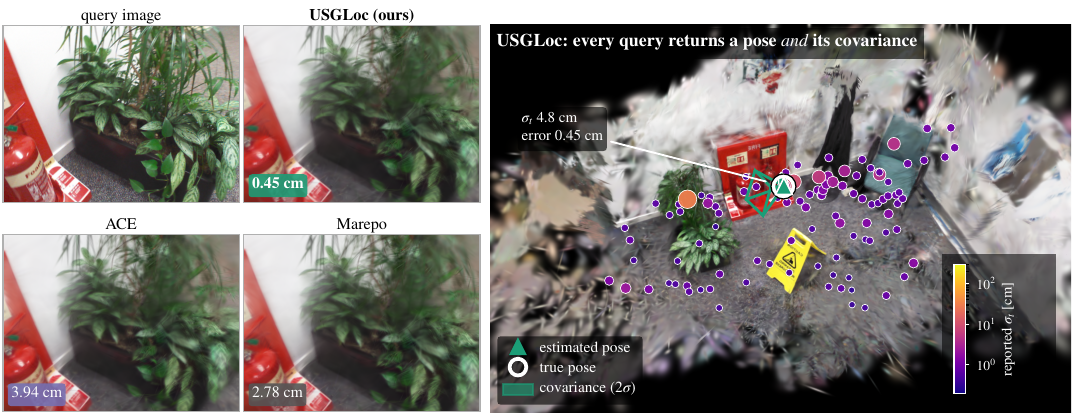}
\caption{\method{} returns a pose \emph{and} its covariance. Left: a 7Scenes \textit{Fire} query and the map rendered at each method's pose, with the translation error. Right: every test query, colored by its predicted $\sigma_t$, and for the query on the left the estimate, the true pose and the $2\sigma$ covariance.}
\label{fig:teaser}
\end{figure}

Even methods that model uncertainty stop short of returning a pose distribution. Wu and Campbell~\cite{ksenet} learn measurement-error distributions for 2D retrieval-based localization, while UGS-Loc~\cite{ugsloc} uses Fisher information to quantify uncertainty internally but still returns a point estimate. Evidential semantic mapping~\cite{e2bki} propagates per-observation uncertainty using Evidential Deep Learning (EDL)~\cite{edl} and Dempster--Shafer theory (DST), yet does not carry this uncertainty through to the pose estimate used by the robot. To our knowledge, no existing method returns a pose distribution from a Gaussian-splatting map.

\method{} addresses this gap through a simple principle: \emph{map uncertainty should guide every stage of localization and remain explicit in the final pose estimate}. To achieve this, each object-level Gaussian primitive stores its geometry, a feature embedding, and a Dempster--Shafer belief with an explicit vacuity mass. Query observations are encoded using the same evidential representation, placing map and query uncertainty on a common scale. Vacuity first guides 2D--3D semantic matching, transforming retrieval ambiguity into multiple weighted pose hypotheses. It then regulates correspondence selection during pose correction and is rasterized alongside scene attributes to provide per-pixel confidence weights for photometric refinement. Finally, a tempered Laplace approximation estimates the covariance of each refined hypothesis, producing a Gaussian-mixture posterior on $\mathrm{SE}(3)$ that can be condensed into a single Gaussian for downstream Bayesian filtering. Our main contributions are summarized as follows:

\begin{itemize}
\item \textbf{Probabilistic localization with 3D Gaussian Splatting.} We present the first 3DGS localizer that outputs a posterior over $\mathrm{SE}(3)$, represented as a Gaussian mixture obtained from Laplace approximations around refined pose hypotheses and condensed into a single Gaussian for downstream filtering.

\item \textbf{End-to-end uncertainty propagation from map to pose.} We introduce an evidential semantic Gaussian map in which Dempster--Shafer vacuity explicitly models epistemic uncertainty and consistently governs retrieval, correspondence selection, residual weighting, and pose uncertainty estimation.

\item \textbf{Accurate localization without pose priors.} We develop a vacuity-aware descriptor-field refinement framework that corrects pose hypotheses directly from the map, enabling robust and highly accurate localization without requiring an external pose prior.
\end{itemize}

\section{Related Work}

\subsection{Visual Localization}
APR methods~\cite{posenet,marepo} regress camera pose directly from an image. They are fast and compact, but their lack of explicit geometric constraints makes accuracy sensitive to the training distribution. SCR methods~\cite{dsacstar,ace} predict 2D--3D correspondences and recover the pose using PnP and RANSAC. Their geometric formulation supports high accuracy on indoor benchmarks, although they typically require scene-specific training. Feature-based pipelines~\cite{superpoint} remain competitive but depend on local appearance, making them sensitive to lighting changes and weak texture. These pipelines typically return point estimates and confidence indicators alone do not provide a calibrated pose covariance.

\subsection{Rendering-Based Localization}
NeRF-based localizers refine camera poses through view synthesis, but their rendering cost limits efficiency. 3DGS~\cite{kerbl3dgs} supports fast rendering and has enabled several localization approaches. iComMa~\cite{icomma} inverts the renderer through gradient descent, while GS-CPR~\cite{gscpr}, GSplatLoc~\cite{gsplatloc}, and STDLoc~\cite{stdloc} refine poses by matching the query against rendered images or features. UGS-Loc~\cite{ugsloc} is the closest to our work. It refines an SCR pose prior using Monte Carlo pose particles weighted by a rendered Fisher-information uncertainty map, which also guides PnP-RANSAC sampling. Its uncertainty is estimated post hoc from geometry and used internally and it returns a single pose without covariance or calibration and does not incorporate semantic evidence. SGLoc~\cite{sgloc} introduces semantic 2D--3DGS retrieval to obtain a coarse pose without an external prior, while Chu and Kim~\cite{chukim} suppress dynamic content by retaining robust objects selected by a language model. These semantic approaches use discrete selection, whereas \method{} continuously weights matches and residuals using the map's own evidence. The methods above return point estimates. \method{} propagates graded uncertainty through localization and returns a pose distribution whose covariance scale is calibrated by a single temperature.

\subsection{Uncertainty in Localization and Semantic Mapping}
Bayesian and ambiguity-aware pose regressors estimate uncertainty but typically rely on static training scenes and dense pose supervision. EDL has also been applied to SCR using NeRF-derived uncertainty~\cite{chen2024edlscr}, without requiring a metric map at query time. Wu and Campbell~\cite{ksenet} learn measurement-error distributions for 2D retrieval-based localization and show that Gaussian mixtures capture errors under adverse conditions. We adopt this distributional view for camera poses on $\mathrm{SE}(3)$. Our focus is on carrying this evidential map uncertainty through localization to the output pose distribution. Where a mapper uses evidence to weight observations, \method{} uses it to weight correspondences and pixel residuals, preserving uncertainty in the final pose estimate.
\section{UsgLoc Methodology}

\begin{figure*}[t]
\centering
\resizebox{0.86\textwidth}{!}{\input{figures/fig1_overview}}
\caption{Overview of \method{}. \textbf{Offline}: an evidential head assigns each Gaussian a semantic opinion $(\mathbf{b},u)$, and these opinions are fused into object-level primitives $\mathcal{G}_i$. \textbf{Coarse localization}: the same head encodes the query, and vacuity-gated matching retrieves the top-$K'$ pose hypotheses. \textbf{Fine localization}: each hypothesis undergoes gated correspondence correction and vacuity-weighted photometric refinement, followed by a tempered Laplace approximation. A shared vacuity channel (gold) guides matching and refinement; a fitted temperature adjusts the covariance scale.}

\label{fig:overview}
\end{figure*}
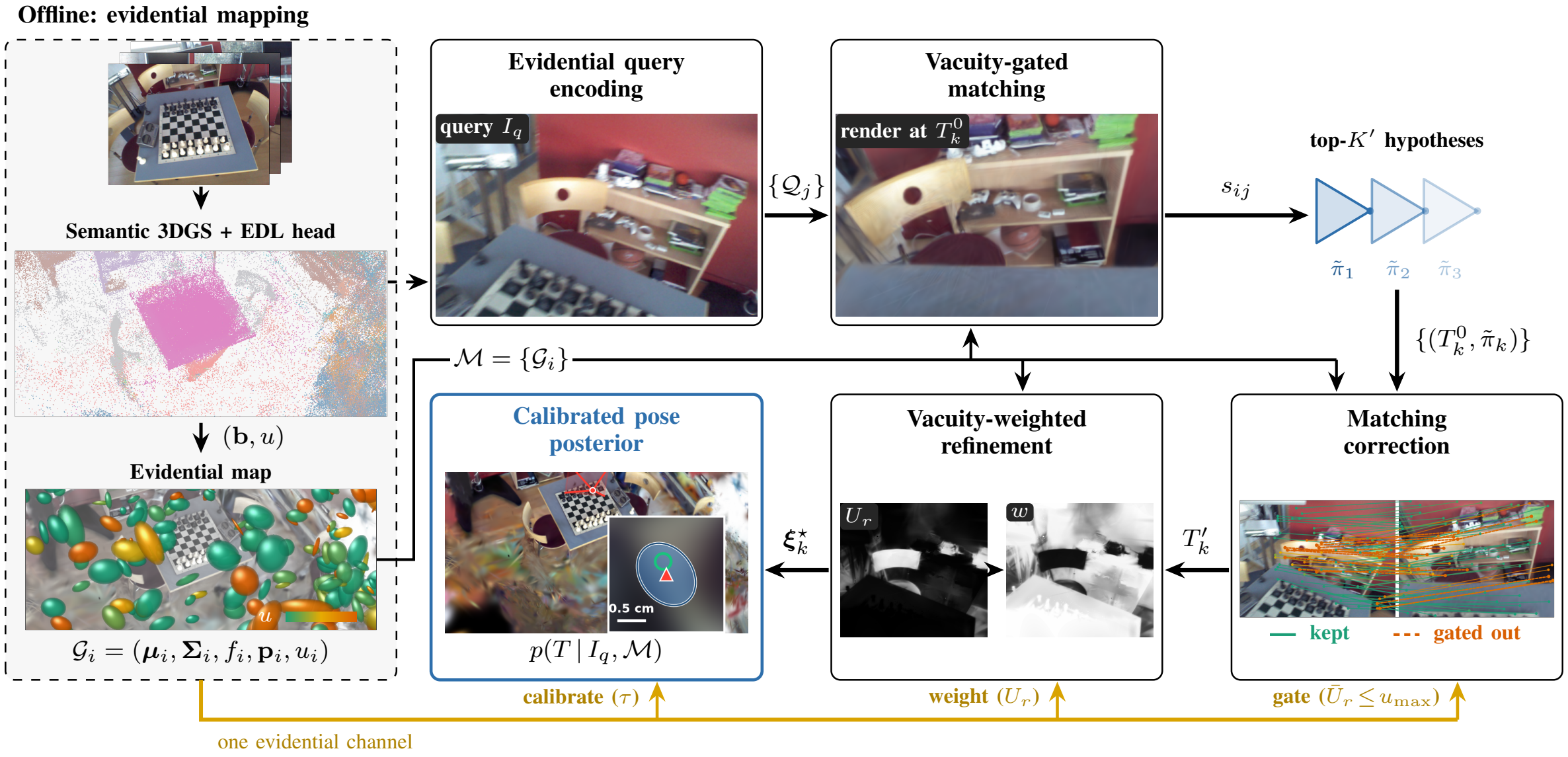

\subsection{Problem Formulation and Overview}
\label{sec:overview}

Given a pre-built semantic Gaussian map $\mathcal{M}$ and a query RGB image $I_q$, conventional localizers estimate a single pose $\hat{T}\in \mathrm{SE}(3)$. Instead, we seek a posterior distribution, $p\big(T\mid I_q,\mathcal{M}\big)$, where $T=[R\,|\,t]$ maps world coordinates to camera coordinates. Our goal is a calibrated uncertainty estimate, such that a credible region with nominal probability $\beta$ contains the true pose in approximately a $\beta$ fraction of queries. To this end, \method{} models uncertainty in both the map and query observations using a shared evidential semantic representation. The resulting vacuity measure captures ambiguity in either source and serves as a common uncertainty signal throughout the pipeline. It guides semantic instance matching, correspondence correction, and photometric refinement, enabling uncertainty to propagate from the map to the final pose estimate (Fig.~\ref{fig:overview}).

The map consists of object-level evidential primitives, $\mathcal{M}=\{\mathcal{G}_i\}_{i=1}^{M}$, together with the underlying 3DGS representation used for rendering. Each object-level primitive is defined as 
\begin{equation} \mathcal{G}_i=\big(\bm{\mu}_i,\bm{\Sigma}_i,f_i,\mathbf{p}_i,u_i\big), \label{eq:primitive} 
\end{equation} 
where $\bm{\mu}_i\in\mathbb{R}^3$ and $\bm{\Sigma}_i\in\mathbb{R}^{3\times3}$ parameterize the primitive geometry, $f_i\in\mathbb{R}^d$ denotes a $d$-dimensional feature embedding, $\mathbf{p}_i\in\Delta^{C-1}$ is a belief distribution over $C$ semantic categories, and $u_i\in[0,1]$ is the corresponding vacuity mass (Sec.~\ref{sec:map}). Similarly, each query instance $\mathcal{Q}_j=(\mathbf{x}_j,a_j,f_j,\mathbf{p}_j,u_j),$ stores its instance centroid ($\mathbf{x}_j$), area ($a_j$), and evidential semantic representation ($f_j$, $\mathbf{p}_j$, $u_j$) (Sec.~\ref{sec:query}).

Localization proceeds in a coarse-to-fine manner (Algorithm~\ref{alg:infer}). First, vacuity-aware semantic matching retrieves $K'$ anchor poses (Sec.~\ref{sec:matching}). Each hypothesis is then refined through a render-and-match correction stage that retains only correspondences passing a vacuity gate (Sec.~\ref{sec:correction}). During photometric refinement, rendered vacuity provides per-pixel confidence weights for the image residuals, while a tempered Laplace approximation estimates a covariance for each refined pose (Sec.~\ref{sec:refine}). The resulting Gaussian-mixture posterior captures both ambiguity across hypotheses and local uncertainty around each solution, and can be reduced to a single Gaussian for downstream filtering.

\subsection{Evidential Semantic Gaussian Map}
\label{sec:map}
A semantic classifier with an evidential head~\cite{edl} maps CLIP features to nonnegative evidence $\mathbf{e}=[e_1,\ldots,e_C]$, which parameterizes a Dirichlet distribution via $\alpha_c=e_c+1$. Letting $S=\sum_c \alpha_c$, the expected class probabilities, belief masses, and vacuity are 
\begin{equation} 
\hat{p}_c=\frac{\alpha_c}{S},\qquad b_c=\frac{\alpha_c-1}{S},\qquad u=\frac{C}{S}, 
\label{eq:edl} 
\end{equation} with \(u+\sum_c b_c=1\). Vacuity increases as the total evidence decreases, indicating semantic uncertainty. 
We first assign an evidential opinion to each Gaussian and then aggregate Gaussians into object-level primitives based on spatial and semantic affinity. For a cluster $\mathcal{C}_i$, the geometry $\bm{\mu}_i$, $\bm{\Sigma}_i$ is computed from the member centroids, while the feature $f_i$ is obtained by confidence-weighted averaging.

Semantic opinions are fused using Yager's rule~\cite{yager}, which preserves conflict as ignorance. For two opinions $(\mathbf{b}_1,u_1)$ and $(\mathbf{b}_2,u_2)$, 
\begin{equation} b^c=b_1^c b_2^c+b_1^c u_2+b_2^c u_1,\qquad u=u_1u_2+\eta, 
\end{equation} 
where $\eta=\sum_{x\neq y} b_1^x b_2^y$ is the conflict mass. Unlike Dempster's rule, Yager's rule assigns conflict to ignorance, preventing overconfident beliefs under contradictory evidence. After fusion, semantic probabilities are recovered as $p_i^c=b_i^c+u_i/C$. The resulting vacuity $u_i$ captures both insufficient evidence and semantic conflict. For efficient retrieval, the map is partitioned into overlapping submaps centered at anchor poses sampled along the mapping trajectory.

\subsection{Evidential Query Encoding}
\label{sec:query}
Given a query image $I_q$, FastSAM~\cite{fastsam} extracts instance masks, and CLIP encodes each instance crop as a feature $f_j$. 
To incorporate spatial information, lightweight MLPs encode the normalized instance centroid $\mathbf{x}_j\in[0,1]^2$ and area $a_j$, producing the query descriptor 
\begin{equation} 
d_j= \mathrm{MLP}\!\left[ \phi(f_j)\,\|\,\psi_{\mathbf{x}}(\mathbf{x}_j)\,\|\,\psi_a(a_j) \right], 
\label{eq:querydesc} 
\end{equation} 
where $\phi$ projects the CLIP feature into a shared descriptor space and $\|$ denotes concatenation. Map descriptors $d_i$ are constructed analogously from $f_i$ and geometric features derived from $(\bm{\mu}_i,\bm{\Sigma}_i)$. By using the same evidential head for both map and query representations, \method{} places their uncertainties on a common scale, allowing vacuity to consistently guide subsequent matching and refinement stages.

\subsection{Uncertainty-Weighted Matching and Pose Hypotheses}
\label{sec:matching}

Multi-head self-attention and a feed-forward network aggregate the instance descriptors of a query image or map submap: \begin{equation} 
\begin{aligned} 
\hat{d}&=Q+\mathrm{Attn}(Q,K,V), \qquad \hat{D}=\hat{d}+\mathrm{FFN}(\hat{d}),\\ A&=\mathrm{softmax}\!\left(\mathrm{MLP}(\hat{D})-\lambda_u\mathbf{u}\right),\qquad F=\sum_n A_n \hat{D}_n , \end{aligned} 
\label{eq:pooling} 
\end{equation} 
where $n$ runs over the instances of the image or submap and $\mathbf{u}$ contains their instance vacuities ($u_j$ for queries and $u_i$ for map primitives), $\lambda_u \geq 0$ controls the gating strength, and $F$ is $\ell_2$-normalized. 

The cosine similarity between a query descriptor $F_q$ and a submap descriptor $F_a$ can be expressed as a weighted sum of map-query instance similarities. Each pair is modulated by an evidential gate, 
\begin{equation}
s_{ij}=\underbrace{\cos\!\big(d_i,d_j\big)}_{\text{descriptor similarity}}\cdot
\underbrace{\exp\!\big[-\lambda_u(u_i+u_j)\big]}_{\text{evidential gate}},
\label{eq:gate}
\end{equation}
which suppresses correspondences involving uncertain instances. A global feature descriptor of the query image first retrieves candidate anchors from the mapping trajectory. These candidates are then reranked using the scene-level similarity $\cos(F_q,F_a)$, and the top $K'$ submaps provide coarse pose hypotheses. Retaining multiple hypotheses preserves competing explanations in ambiguous scenes, and their mixture weights are estimated after correction and refinement.

The retrieval encoders are trained with a symmetric InfoNCE loss that aligns query and map descriptors. The evidential semantic head is trained using an evidential objective that combines the expected Brier loss under the predicted Dirichlet distribution with a KL regularizer that discourages unsupported evidence: \begin{equation} 
\footnotesize \mathcal{L}_{\mathrm{EDL}} = \sum_c\left[(y_c-\hat{p}_c)^2+ \frac{\hat{p}_c(1-\hat{p}_c)}{S+1}\right] +\lambda_t\,\mathrm{KL}\!\left[D(\tilde{\bm{\alpha}})\,\|\,D(\mathbf{1})\right], 
\label{eq:edlloss} 
\end{equation} 
where $ \tilde{\alpha}_c = y_c+(1-y_c)\alpha_c $ removes evidence supporting the ground-truth class from the regularization term. This objective encourages accurate class predictions while assigning high vacuity to uncertain or ambiguous samples.

\subsection{Evidential Matching Correction}
\label{sec:correction}
Each retrieved hypothesis is initialized at a map anchor. To enlarge the basin of convergence, we perform a geometric correction before photometric refinement. Given a candidate pose $T$, a single rendering pass produces an RGB image $I_r$, expected depth $D_r$, and vacuity map $U_r$~\eqref{eq:ublend}. A dense matcher establishes correspondences $(\mathbf{x}_k^q,\mathbf{x}_k^r)$ between the query image and the render. Each render-side keypoint is back-projected into the world frame as 
\begin{equation} \mathbf{X}_k=T^{-1}\pi^{-1}\!\left(\mathbf{x}_k^r,D_r(\mathbf{x}_k^r)\right), 
\label{eq:backproject} 
\end{equation} 
where $\pi$ and $\pi^{-1}$ denote projection and depth-based back-projection. The corrected pose is then obtained by
\begin{equation} 
\small T'=\arg\min_{\tilde{T}} \sum_k \mathds{1}\!\left[\bar{U}_r(\mathbf{x}_k^r)\le u_{\max}\right] \rho\!\left( \left\| \pi(\tilde{T}\mathbf{X}_k)-\mathbf{x}_k^q \right\| \right), 
\label{eq:correction} 
\end{equation}
using PnP-RANSAC followed by Levenberg--Marquardt refinement on the inliers. Here, $\rho$ denotes a robust reprojection loss. To ensure that gating reflects uncertainty rather than visibility, the rendered vacuity is normalized by the accumulated opacity, $ \bar{U}_r=U_r/\alpha_r, $ and correspondences exceeding the vacuity threshold \(u_{\max}\) are discarded.

Each Gaussian stores a local descriptor obtained by averaging SuperPoint~\cite{superpoint} descriptors projected from the training images. Over the remaining refinement rounds (up to $R$) in total), a descriptor field rendered at the current pose is matched against the query SuperPoint descriptor map. The round with the largest number of inlier matches yields the corrected pose $T'_k$ and its inlier count $n_k$. A hypothesis is considered registered if at least $n_{\min}$ vacuity-gated correspondences survive and the corrected pose produces a better rendering fit than the initial anchor. Registered hypotheses are ranked by rendering quality, merged when they agree within translation and rotation thresholds $(\delta_t,\delta_r)$, and the top $K$ are retained. Any remaining slots are filled by applying coarse-to-fine photometric refinement directly to the anchors of unregistered hypotheses.

\subsection{Uncertainty-Aware Refinement and Pose Covariance}
\label{sec:refine}
Photometric refinement optimizes each corrected hypothesis through differentiable rendering. We parameterize pose updates as $ T(\bm{\xi})=\exp(\bm{\xi}^{\wedge})T', $ where $\bm{\xi}\in\mathbb{R}^6$ and $\bm{\xi}^{\wedge}\in\mathfrak{se}(3)$. Along with the rendered RGB image $I_r(\bm{\xi})$, we render a per-pixel vacuity map by alpha-blending primitive vacuities:
\begin{equation} U_r(\mathbf{x})= \sum_i u_i\,\alpha_i(\mathbf{x}) \prod_{j<i}\bigl(1-\alpha_j(\mathbf{x})\bigr), 
\label{eq:ublend} 
\end{equation} 
where $\alpha_i(\mathbf{x})$ is opacity contribution at pixel $\mathbf{x}$ \(u_i\) is the vacuity associated with the object-level primitive containing Gaussian $i$. Refinement minimizes the weighted photometric objective 
\begin{equation} E(\bm{\xi})= \sum_{\mathbf{x}} w(\mathbf{x}) \left\| I_q(\mathbf{x})- I_r(\mathbf{x};\bm{\xi}) \right\|^2, \label{eq:refine} 
\end{equation} 
with $ w(\mathbf{x})=\exp\!\big[-\gamma U_r(\mathbf{x})\big], $ where $\gamma\ge0$ controls the influence of vacuity. Pixels supported by uncertain map content therefore contribute less to the optimization. To prevent the optimizer from reducing the objective by artificially increasing uncertainty, the weights are updated between iterations but treated as fixed when differentiating the residuals. Consequently, vacuity serves as a confidence signal derived from the map itself rather than from the current image residuals.

Let $T_k^\star$ denote the refined pose of hypothesis $k$. We linearize the pose locally as $ T=\exp(\delta\bm{\xi}^{\wedge})T_k^\star, $ and form the stacked RGB residual vector $\mathbf{r}$ using the unweighted residuals. With the vacuity-based weights fixed at the solution, let $ J=\left.\frac{\partial \mathbf{r}}{\partial \delta\bm{\xi}}\right|_{\mathbf{0}}, $ and let $W$ be the diagonal matrix obtained by repeating each pixel weight for its three color channels. A Laplace approximation based on the Gauss--Newton curvature yields 
\begin{equation} 
\delta\bm{\xi}\sim\mathcal{N}(\mathbf{0},\bm{\Sigma}_{\bm{\xi},k}), \qquad \bm{\Sigma}_{\bm{\xi},k} \approx \hat{\sigma}_k^2 \left(J^\top WJ\right)^{-1}, 
\label{eq:laplace} 
\end{equation} 
where $ \hat{\sigma}_k^2= \frac{\mathbf{r}^\top W\mathbf{r}}{n-6} $ estimates the residual variance from the $n$ stacked observations. Well-constrained poses yield smaller covariance, whereas weakly constrained directions result in larger uncertainty. Because correlated residuals, model mismatch, and non-Gaussian errors can make this approximation overconfident, we apply a single positive temperature $\tau$
 to rescale the covariance.

Each refined hypothesis contributes both a mode and a covariance to the pose posterior. Hypotheses whose renders are inconsistent with the query, as determined by PSNR and feature-similarity checks, are discarded. The remaining hypotheses define a Gaussian-mixture approximation, 
\begin{equation} 
p\!\left(T\mid I_q,\mathcal{M}\right) \approx \sum_k \pi_k\, \mathcal{N}_{\mathrm{SE}(3)} \!\left( T;T_k^\star,\tau\bm{\Sigma}_{\bm{\xi},k} \right), 
\label{eq:gmm} 
\end{equation} 
where $\pi_k$ is the mixture weight of hypothesis $k$, $\tau$ is the covariance temperature, and $\mathcal{N}_{\mathrm{SE}(3)}(T;T_k^\star,\bm{\Sigma}_{\bm{\xi},k})$ denotes the local pose distribution induced by $ T=\exp(\delta\bm{\xi}^{\wedge})T_k^\star, \delta\bm{\xi}\sim\mathcal{N}(\mathbf{0},\bm{\Sigma}_{\bm{\xi},k}). $ The mixture captures both global ambiguity across competing hypotheses and local uncertainty around each refined pose. 
In addition, the mixture weights should reflect the quality of the corrected hypotheses rather than the initial retrieval scores, which may become unreliable after large pose corrections, especially in repetitive environments. We therefore define 
\begin{equation} 
\pi_k \propto s_k\, \max\!\left( \frac{n_k}{\max_j n_j}, \epsilon \right), \qquad \sum_k \pi_k = 1, 
\label{eq:weights} 
\end{equation} 
where 
$\epsilon>0$ assigns a small nonzero weight to hypotheses that fail to register, and $s_k$ is an \emph{anchor-agreement} score that counts how many shortlisted anchors converge to the same refined pose. As a result, poses supported by multiple independent initializations receive higher probability. Render fidelity is used only to reject inconsistent hypotheses, since visually similar renders can arise from distinct poses in repetitive scenes.


For downstream Bayesian filtering, the Gaussian-mixture posterior is reduced to a single Gaussian by moment matching in a common local chart. Let $T_{\mathrm{ref}}$ be a reference pose and define the local coordinates of component $k$ as $ \mathbf{m}_k= \log\!\left(T_k^\star T_{\mathrm{ref}}^{-1}\right)^\vee $. Strictly, $\bm{\Sigma}_{\bm{\xi},k}$ should be transported to the reference tangent space through the $\mathrm{SE}(3)$ adjoint. Since the retained hypotheses are close after merging, we neglect this transport and use the first-order approximation $\bm{\Sigma}_{\bm{\xi},k}^{(\mathrm{ref})}\approx \bm{\Sigma}_{\bm{\xi},k}$. The matched Gaussian moments are
\begin{equation} 
\footnotesize \bm{\mu} = \sum_k \pi_k \mathbf{m}_k, \bm{\Sigma} = \sum_k \pi_k \left[ \bm{\Sigma}_{\bm{\xi},k} + (\mathbf{m}_k-\bm{\mu}) (\mathbf{m}_k-\bm{\mu})^\top \right]. 
\label{eq:momentmatch} 
\end{equation}

The second term captures disagreement among hypotheses and increases the resulting uncertainty when multiple plausible poses exist. The corresponding pose mean is $ \bar{T} = \exp(\bm{\mu}^{\wedge})T_{\mathrm{ref}}, $ while the covariance is expressed in the perturbation coordinates required by the downstream filter. 
In multimodal settings, $\bar{T}$ may lie between distinct pose modes and therefore correspond to a low-probability solution, whereas $\hat{T}$ always represents a valid posterior mode.

\begin{algorithm}[t]
\caption{\method{} inference for one query image}
\label{alg:infer}
\algrenewcommand\algorithmiccomment[1]{\hfill{\color{outLn!80!black}\small\textit{#1}}}
\newcommand{\stage}[1]{\Statex\hspace{-\algorithmicindent}\textbf{#1}}
\begin{algorithmic}[1]
\Require $I_q$, map $\mathcal{M}$, anchors $\{T_a,F_a\}$, temperature $\tau$
\Ensure $p(T\,|\,I_q,\mathcal{M})$ \eqref{eq:gmm}, pose $\hat T$, covariance $\bm\Sigma$

\Comment{Evidential query encoding}
\State $\{\mathcal{Q}_j\}\gets$ FastSAM, CLIP and EDL \eqref{eq:edl} per instance
\State $d_j\gets$ \eqref{eq:querydesc};\ \ $F_q\gets$ gated pooling \eqref{eq:pooling}

\Comment{Vacuity-gated retrieval}
\State shortlist anchors by whole-image similarity, gate $s_{ij}$ \eqref{eq:gate}
\State $\{T^0_k\}_{k=1}^{K'}\gets$ top-$K'$ by $\cos(F_q,F_a)$

\Comment{Matching correction}
\For{$k=1,\dots,K'$}
  \State $(T'_k,n_k)\gets$ \eqref{eq:correction} from $T^0_k$, $\le R$ rounds, $\bar U_r\le u_{\max}$
\EndFor
\State rank registered $T'_k$ ($n_k\ge n_{\min}$) by fidelity
\State merge $T'_k$ within $(\delta_t,\delta_r)$, $s_k\gets$ count; keep the top $K$
\State fill free slots: coarse-to-fine \eqref{eq:refine} from unregistered $T^0_k$

\Comment{Vacuity-weighted refinement}
\For{each kept $k$}
  \State $\bm\xi^\star_k\gets\arg\min E(\bm\xi)$ \eqref{eq:refine}, $w=e^{-\gamma U_r}$ 
  \State re-correct at $\bm\xi^\star_k$ if fidelity improves
  \State $\bm\Sigma_{\bm\xi,k}\gets\hat\sigma_k^2(J^\top WJ)^{-1}$ \eqref{eq:laplace}
\EndFor

\Comment{Calibrated pose posterior}
\State $\pi_k\propto s_k\max(n_k/\max_j n_j,\epsilon)$ \eqref{eq:weights}
\State $\hat T\gets$ top mode; $\bm\Sigma\gets$ \eqref{eq:momentmatch}
\State \Return $p(T\,|\,I_q,\mathcal{M})$, $\hat T$, $\bm\Sigma$
\end{algorithmic}
\end{algorithm}

\section{Experiments}
\begin{table*}[t]
\centering
\caption{Median error (cm/$^\circ$) on 7Scenes dataset. \textbf{Bold} and \underline{underlined} values mark the best and second-best results.}
\label{tab:7scenes}
\centering\scriptsize\setlength{\tabcolsep}{3.0pt}
\begin{tabularx}{0.92\linewidth}{@{}l||YYYYYYY|Y@{}}
\toprule
Method & Chess & Fire & Heads & Office & Pumpkin & Kitchen & Stairs & Average\\
\midrule
PoseNet~\cite{posenet} & 13.54/4.43 & 36.03/10.19 & 19.56/13.06 & 21.60/6.02 & 23.46/4.19 & 27.77/5.37 & 43.70/10.86 & 26.52/7.73\\
Marepo~\cite{marepo} & 1.90/0.83 & 2.30/0.92 & 2.10/1.24 & 2.90/0.93 & 2.50/0.88 & 2.90/0.98 & 5.90/1.48 & 2.90/1.04\\
DSAC*~\cite{dsacstar} & \underline{0.50}/\underline{0.17} & \underline{0.78}/\underline{0.29} & \underline{0.50}/0.34 & \underline{1.19}/0.35 & 1.19/0.29 & \textbf{0.72}/\textbf{0.21} & \underline{2.65}/\underline{0.78} & \underline{1.07}/0.35\\
ACE~\cite{ace}& 0.55/0.18 & 0.83/0.33 & 0.53/\underline{0.33} & \textbf{1.05}/\textbf{0.29} & \underline{1.06}/\textbf{0.22} & \underline{0.77}/\textbf{0.21} & 2.89/0.81 & 1.10/\underline{0.34}\\
GSplatLoc~\cite{gsplatloc} & \textbf{0.39}/\textbf{0.13} & 0.91/\underline{0.29} & 0.94/0.50 & 1.41/\underline{0.32} & 1.41/0.26 & 1.32/\underline{0.29} & 3.44/0.82 & 1.40/0.37\\
\textbf{\method{}} & \textbf{0.39}/\textbf{0.13} & \textbf{0.51}/\textbf{0.22} & \textbf{0.48}/\textbf{0.30} & \textbf{1.05}/\underline{0.32} & \textbf{1.04}/\underline{0.23} & 0.85/\textbf{0.21} & \textbf{1.47}/\textbf{0.43} & \textbf{0.83}/\textbf{0.26}\\
\bottomrule
\end{tabularx}
\end{table*}
\subsection{Experimental Setup}
\label{sec:setup}
\textbf{Datasets and baselines.} We evaluate on 7Scenes~\cite{sevenscenes_b} and 12Scenes~\cite{twelvescenes} using the SfM pseudo-ground-truth poses and associated per-scene focal lengths~\cite{brachmann2021dslam}.
We compare with the absolute pose regressors PoseNet~\cite{posenet} and Marepo~\cite{marepo}, the scene-coordinate regressors DSAC*~\cite{dsacstar} and ACE~\cite{ace}, and the Gaussian-splatting localizer GSplatLoc~\cite{gsplatloc}. None of these baselines reports a pose covariance, so for uncertainty comparisons, we augment ACE with two confidence signals: its inlier count and a PnP covariance estimated from its scene-coordinate prediction.

\textbf{Metrics.} We report median translation and rotation errors. Calibration is evaluated through empirical coverage at nominal levels of 68.3\%, 95.4\%, and 99.7\%. A query is covered when its squared Mahalanobis pose error $d^2$ is below the corresponding quantile $\chi^2_6$~\cite{ksenet}. We also report expected calibration error (ECE) over 120 nominal levels, and the area under the sparsification error curve (AUSE)~\cite{ause}, which measures agreement between uncertainty-based and oracle error rankings.

\begin{figure*}[!h]
\centering
\includegraphics[width=0.92\textwidth]{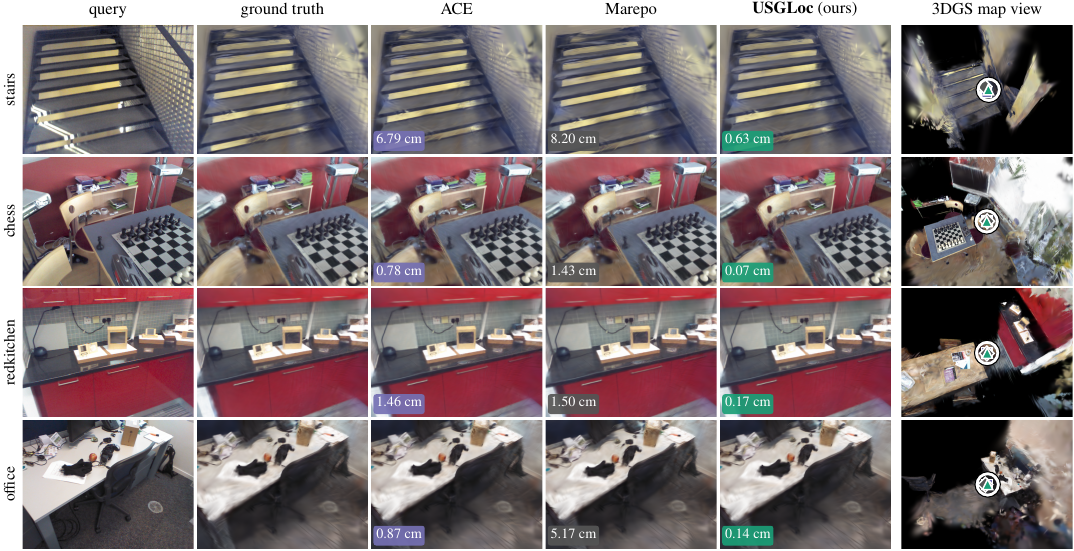}
\caption{Map rendered at the pose of ACE, Marepo and \method{} on the same queries, with a free-camera view ($\square$ ACE, $\Diamond$ Marepo, $\triangle$ ours, $\bigcirc$ true pose).}
\label{fig:qual3}
\end{figure*}

\textbf{Implementation.} We initialize gsplat maps from back-projected depth and optimize them with an $L_1$ depth term. For each scene, training-side frames are used to select between initial fits at $320\times240$ and $640\times480$. The selected map is then fine-tuned at $640\times480$ with densification disabled to preserve the association between Gaussians and their distilled semantics. Every twentieth mapping frame supplies an anchor pose and semantic observations from FastSAM-s masks and CLIP ViT-B/16 crop embeddings. A two-layer evidential MLP over $C=25$ indoor classes is trained separately for each benchmark and shared between map and query encoding. At query time, gated similarity reranks a CLIP shortlist of ten anchors. The top $K'=8$ hypotheses undergo correction, and the best $K=3$ are refined and polished. We set $\lambda_u=2$ and $\gamma=3$ using training-side validation frames. The other parameters are fixed: $R=8$, $R_{\mathrm{M}}=3$, $n_{\min}=8$, $u_{\max}=0.9$, $\delta_t=1$\,cm, $\delta_r=2^\circ$, 
$\epsilon=0.05$ and $N_J=4096$. For each scene, a scalar temperature is fitted on 30 training-side frames using $\tau=\operatorname{median}(d^2)/\chi^2_{6,0.5}$, where $d^2$ is computed from the untempered covariance and $\chi^2_{6,0.5}$ is the median of the reference distribution. The main evaluation uses 100 uniformly subsampled test frames per scene. 

\subsection{Localization Accuracy}

\begin{figure}[t]
\centering
\includegraphics[width=\columnwidth]{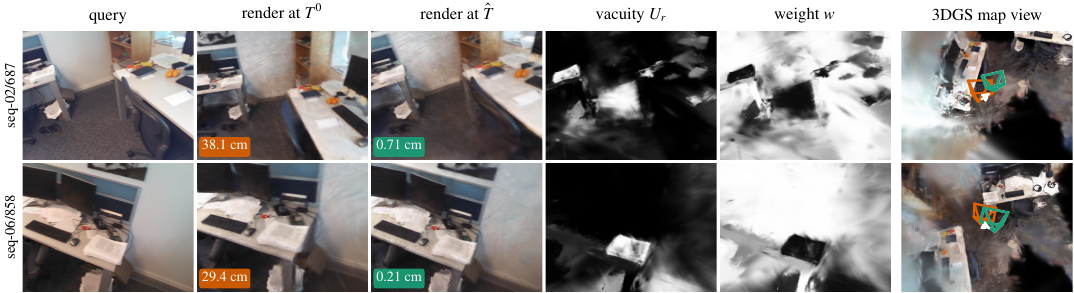}
\caption{Localization stages: query, render at the retrieved pose $T^0$ and at the refined pose $\hat T$, vacuity $U_r$ (bright: vacuous), weight $w=e^{-\gamma U_r}$, and a map view of $T^0$ (orange), $\hat T$ (green) and the true pose (white).}
\label{fig:qual}
\end{figure}

Among the methods in Table~\ref{tab:7scenes}, \method{} achieves the lowest average scene-median errors on 7Scenes, reaching 0.83\,cm in translation and 0.26$^\circ$ in rotation without an external pose prior. Its success rate at $2\,\mathrm{cm}/2^\circ$ is 87\%. Its median translation error is best or tied for best on six of the seven scenes. Figs.~\ref{fig:qual3} and~\ref{fig:qual} show successful cases, comparing rendered alignments and illustrating pose refinement with vacuity-based pixel weights. On 12Scenes (Table~\ref{tab:12scenes}), \method{} achieves an average scene-median translation error of 0.62\,cm, compared with 0.70\,cm for ACE. Its average rotation error is 0.26$^\circ$, tied with ACE at the reported precision. Translation error is strictly lower than all listed baselines on seven scenes and tied for best on one additional scene.

\begin{table*}[t]
\centering
\caption{Median error (cm/$^\circ$) on 7Scenes dataset. \textbf{Bold} and \underline{underlined} values mark the best and second-best results.}
\label{tab:12scenes}
\scriptsize
\centering\scriptsize\setlength{\tabcolsep}{3.0pt}
\begin{tabularx}{\linewidth}{@{}l||YYYYYYYYYYYY|Y@{}}
\toprule
\multirow{2}{*}{Method}& \multicolumn{2}{c}{Apartment 1} & \multicolumn{4}{c}{Apartment 2} & \multicolumn{4}{c}{Office 1} & \multicolumn{2}{c}{Office 2} & \multirow{2}{*}{Avgarage}\\
\cmidrule(lr){2-3}\cmidrule(lr){4-7}\cmidrule(lr){8-11}\cmidrule(lr){12-13}
 & Kitchen & Living & Bed & Kitchen & Living & Luke & Gates362 & Gates381 & Lounge & Manolis & 5a & 5b & \\
\midrule
PoseNet~\cite{posenet}& 11.53/5.89 & 10.73/4.54 & 13.98/4.60 & 16.76/7.53 & 11.94/6.85 & 15.32/5.06 & 7.45/4.21 & 14.41/5.58 & 12.67/4.27 & 12.10/4.78 & 14.96/5.06 & 20.06/4.55 & 13.49/5.24\\
Marepo~\cite{marepo} & 1.90/1.20 & 1.70/0.90 & 2.00/1.00 & 2.10/1.10 & 1.80/0.90 & 2.30/1.30 & 1.70/0.90 & 2.40/1.20 & 1.90/1.00 & 1.90/0.90 & 2.00/0.90 & 2.90/1.10 & 2.10/\underline{1.04}\\
ACE~\cite{ace} & \underline{0.53}/\underline{0.27} & \underline{0.60}/\underline{0.19} & \textbf{0.49}/\textbf{0.20} & 0.63/\underline{0.26} & \textbf{0.59}/\textbf{0.23} & \textbf{0.76}/\textbf{0.27} & \underline{0.69}/\textbf{0.22} & \underline{0.81}/0.32 & \textbf{0.84}/\textbf{0.21} & \underline{0.76}/\underline{0.28} & \underline{0.86}/\underline{0.33} & \textbf{0.82}/\underline{0.28} & \underline{0.70}/\textbf{0.26}\\
GSplatLoc~\cite{gsplatloc} & 1.47/0.66 & 0.64/0.32 & \underline{1.22}/0.49 & \underline{0.49}/0.27 & 0.73/0.35 & 1.76/0.69 & 1.60/0.52 & 1.99/\underline{0.26} & 1.91/0.81 & 1.67/0.83 & 2.76/1.08 & 6.05/1.89 & 1.85/\underline{0.72}\\
\textbf{\method{}} & \textbf{0.44}/\textbf{0.24} & \textbf{0.42}/\textbf{0.18} & \textbf{0.49}/\underline{0.22} & \textbf{0.37}/\textbf{0.19} & \underline{0.65}/\underline{0.27} & \underline{0.91}/\underline{0.30} & \textbf{0.59}/\underline{0.26} & \textbf{0.52}/\textbf{0.22} & \underline{0.93}/\underline{0.36} & \textbf{0.62}/\textbf{0.26} & \textbf{0.68}/\textbf{0.30} & \underline{0.83}/\textbf{0.27} & \textbf{0.62}/\textbf{0.26}\\
\bottomrule
\end{tabularx}
\end{table*}

\subsection{Uncertainty Calibration}
\label{sec:calib}

\begin{figure}[t]
\centering
\includegraphics[width=\columnwidth]{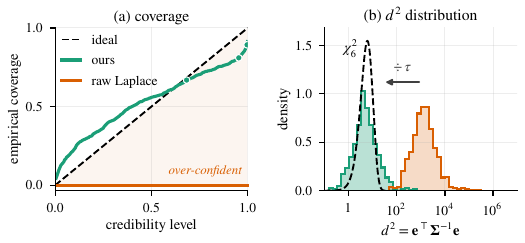}
\caption{Calibration on 7Scenes. (a) Empirical coverage against the $\chi^2_6$ credibility level, with and without temperature scaling. (b) Squared Mahalanobis errors before and after temperature scaling, compared with the $\chi^2_6$ reference. Scaling reduces the discrepancy, but tail undercoverage remains.}
\label{fig:calib}
\end{figure}

\begin{figure}[t]
\centering
\includegraphics[width=\columnwidth]{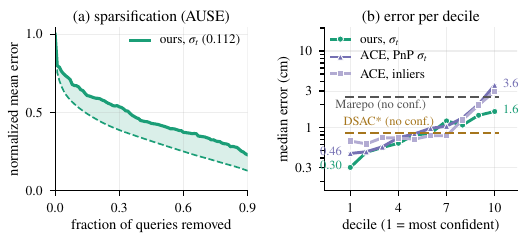}
\caption{Uncertainty quality on the 7Scenes query set. (a) Sparsification curve of \method{} ranked by $\sigma_t$; the dashed curve shows the oracle ranking and the shaded area indicates AUSE. (b) Median translation error by confidence decile, with ACE ranked by PnP covariance or inlier count.}
\label{fig:unc}
\end{figure}

Figure~\ref{fig:calib} and Table~\ref{tab:calib} report calibration on the 700 test queries from 7Scenes. The raw Laplace covariance covers no queries at the three reported nominal levels (Fig.~\ref{fig:calib}a), indicating severe underestimation of uncertainty. Per-scene temperature scaling substantially improves coverage, with the nominal 68.3\% region containing 66.9\% of queries. Coverage remains below nominal in the tails, however, reaching only 81.0\% and 89.3\% at the 95.4\% and 99.7\% levels. The uncertainty also carries information about localization error. The median translation error is 0.30\,cm for the most confident 10\% of queries and 1.62\,cm for the least confident 10\% (Fig.~\ref{fig:unc}b). On scenes containing failures, the reported translation uncertainty $\sigma_t$ is 2.5--17 times larger for failures than for successes.

\textbf{Comparison with a scene-coordinate regressor.} On the same query set, ACE and the DSAC$^*$ solver has a pooled median translation error of 0.87\,cm, compared with 0.77\,cm for \method{} (Table~\ref{tab:selective}). We evaluate ACE's inlier count and a Gauss--Newton PnP covariance computed from its scene-coordinate predictions.
ACE's tempered PnP covariance has a lower ECE than ours (0.038 versus 0.087) and a lower AUSE (0.076 versus 0.112). Ranking by ACE's inlier count performs worse than either covariance-based ranking, with an AUSE of 0.170. Nevertheless, \method{} retains lower absolute translation error at every retained fraction. On each method's most confident 10\% of queries, the median errors are 0.30\,cm for \method{} and 0.46\,cm for ACE with PnP covariance.

\textbf{Selective rejection and downstream fusion.} Translation uncertainty separates our failures beyond 5\,cm from successful queries with a ROC AUC of 0.93. Retaining the most confident half reduces the pooled median error from 0.77 to 0.50\,cm (Table~\ref{tab:selective}). ACE's confidence signals separate its own failures more effectively. On the other hand, we evaluate a constant-velocity EKF on one continuous sequence. Relative to a fixed covariance tuned on the other two sequences, per-query covariance reduces the median trajectory error on Chess from 0.56 to 0.45\,cm. It barely changes Kitchen (0.71 to 0.70\,cm) and increases the error on Stairs from 2.05 to 2.43\,cm. 

\textbf{Sensitivity to map quality.}\label{sec:robust}
We reduce the Chess mapping density from every fifth frame to every fortieth or eightieth frame, or reduce semantic observations from every twentieth frame to every eightieth or two-hundredth frame. Across these variants, the median error lies between 0.37 and 0.40\,cm, against 0.39\,cm for the full map, and every query is localized within 5\,cm and 5$^\circ$. After temperature scaling, coverage at the nominal 95.4\% level lies between 88\% and 93\%, against 91\% for the full map. Accuracy and calibration are therefore insensitive to these reductions.

\begin{table}[t]
\centering
\caption{Calibration of \method{} on 7Scenes over the 700 queries.}
\label{tab:calib}
\scriptsize
\centering\scriptsize\setlength{\tabcolsep}{0.5pt}
\begin{tabularx}{\linewidth}{@{}l||YYYYY@{}}
\toprule
Scene & Cov.\,$68$ (\%)& Cov.\,$95$ (\%)& Cov.\,$99.7$ (\%)& AUSE (t)\,$\downarrow$ & ECE\,$\downarrow$\\
\midrule
Ideal $\chi^2$ ref. & 68.3 & 95.4 & 99.7 & 0.000 & 0.000 \\
\midrule
Chess & 75.0 & 91.0 & 94.0 & 0.128 & 0.063 \\
Fire & 60.0 & 80.0 & 90.0 & 0.191 & 0.078 \\
Heads & 76.0 & 81.0 & 87.0 & 0.220 & 0.189 \\
Office & 60.0 & 71.0 & 87.0 & 0.170 & 0.082 \\
Pumpkin & 71.0 & 83.0 & 89.0 & 0.088 & 0.084 \\
Kitchen & 70.0 & 86.0 & 89.0 & 0.168 & 0.090 \\
Stairs & 56.0 & 75.0 & 89.0 & 0.143 & 0.110 \\
\midrule
Pooled & 66.9 & 81.0 & 89.3 & 0.112 & 0.087 \\
\bottomrule
\end{tabularx}
\end{table}

\begin{table}[t]
\centering
\caption{Median translation error (cm) when it keeps its most-confident fraction on 7Scenes over 700 queries.}
\label{tab:selective}
\footnotesize
\centering\scriptsize\setlength{\tabcolsep}{0.5pt}
\begin{tabularx}{\linewidth}{@{}l||YYYYYY@{}}
\toprule
\multirow{2}{*}{Method} & \multicolumn{6}{c}{Queries kept (\%)}\\
\cmidrule(lr){2-7}
 & 100 & 90 & 70 & 50 & 30 & 10\\
\midrule
Marepo~\cite{marepo} & 2.53 & 2.53 & 2.53 & 2.53 & 2.53 & 2.53 \\
DSAC*~\cite{dsacstar} & 0.86 & 0.86 & 0.86 & 0.86 & 0.86 & 0.86 \\
ACE~\cite{ace}, inlier count & 0.87 & 0.82 & 0.73 & 0.70 & 0.67 & 0.67 \\
ACE~\cite{ace}, PnP covariance & 0.87 & 0.81 & 0.71 & 0.60 & 0.49 & 0.46 \\
\textbf{\method{}}& \textbf{0.77} & \textbf{0.72} & \textbf{0.62} & \textbf{0.50} & \textbf{0.41} & \textbf{0.30} \\
\bottomrule
\end{tabularx}
\end{table}

\subsection{Ablation and Runtime}
\label{sec:ablation}
\textbf{Ablation studies.} Table~\ref{tab:ablation} ablates the three contributions on Office from 7Scenes and Lounge from 12Scenes. Without the correction, refinement starts from the retrieved anchors, and without the pose mixture a single hypothesis is kept ($K{=}1$). The prior-free correction carries the accuracy. Without it, the median error triples on Office and doubles on Lounge. The share of Office queries within 5\,cm and 5$^\circ$ falls from 100\% to 57\%. The evidential channel and the pose mixture act mainly on calibration. On Lounge, removing them raises the ECE from 0.115 to 0.173 and 0.202, respectively, while the median error changes little. 

\begin{table}[t]
\centering
\caption{Ablation of the three contributions: median translation error (cm), success rate within 5\,cm and 5$^\circ$ (SR$_5$, \%), and ECE. Without the evidential channel, the head is a softmax head and no vacuity gate or pixel weight is applied.}
\label{tab:ablation}
\scriptsize
\centering\scriptsize\setlength{\tabcolsep}{1.1pt}
\begin{tabularx}{\linewidth}{@{}l||YYY|YYY@{}}
\toprule
\multirow{2}{*}{Variant}& \multicolumn{3}{c|}{Office} & \multicolumn{3}{c}{Lounge} \\
& med. & SR$_5$ & ECE & med. & SR$_5$ & ECE \\
\midrule
\textbf{\method{}} & \textbf{1.04} & \textbf{100} & \textbf{0.083} & \textbf{0.93} & \textbf{93} & \textbf{0.115} \\
w/o prior-free correction & 3.40 & 57 & 0.174 & 1.86 & 80 & 0.136 \\
w/o evidential channel & 1.25 & 88 & 0.109 & 1.12 & 88 & 0.173 \\
w/o pose mixture & 1.18 & 90 & 0.096 & 0.99 & 91 & 0.202 \\
\bottomrule
\end{tabularx}
\end{table}

\textbf{Runtime.} On an RTX 4070 Ti, localization in the seed-0 runs of Table~\ref{tab:7scenes} takes a median of 10.1\,s per query, after query encoding with a median of 0.46\,s. Table~\ref{tab:runtime} breaks the per-query time down in a separate profiling run with the GPU synchronized at every stage boundary; its mean is 12.19\,s per query. Matching correction across $K'=8$ hypotheses accounts for 78.2\% of the profiled runtime, and the polish round accounts for another 14.0\%. These stages are the principal targets for acceleration.

\begin{table}[t]
\centering
\caption{Time per query of the main configuration: mean seconds and share of the total.}
\label{tab:runtime}
\footnotesize
\centering\scriptsize\setlength{\tabcolsep}{4.0pt}
\begin{tabularx}{\linewidth}{@{}l||YYY@{}}
\toprule
Stage & Time (s) & Share (\%)\\
\midrule
Query encoding and shortlist & 0.49 & 4.0\\
Gated matching, retrieval and mixture weights & $<$0.01 & $<$0.1\\
Matching correction, $K'{=}8$ & 9.54 & 78.2\\
Refinement and Laplace covariance, $K{=}3$ & 0.45 & 3.7\\
Polish round & 1.71 & 14.0\\
\midrule
Total & 12.19 & 100\\
\bottomrule
\end{tabularx}
\end{table}

\subsection{Limitations}
The Gaussian approximation used for each pose hypothesis cannot fully capture heavy-tailed errors, and temperature scaling still exhibits undercoverage at high confidence levels. Estimating covariance directly from correction correspondences is a promising direction for improving uncertainty calibration. The evidential representation also depends on the quality of the segmentation and feature-extraction models. Unsegmented regions cannot contribute to instance matching, and ambiguous features do not always yield high vacuity. In addition, scene-coordinate regression methods achieve higher accuracy on the Kitchen scene, while Pumpkin retains a noticeable failure tail. Finally, EKF experiments indicate that per-query pose covariances do not yet translate into consistent improvements in downstream trajectory accuracy.

\section{Conclusion}

We presented \method{}, an evidential semantic 3DGS localizer that estimates a distribution over camera pose rather than a single pose estimate. A shared evidential representation propagates semantic uncertainty throughout the localization pipeline, guiding instance matching, correspondence selection, and pixel-wise refinement. Using tempered Laplace approximations, \method{} assigns covariances to refined pose hypotheses, producing a Gaussian-mixture posterior on $\mathrm{SE}(3)$ that can be reduced to a single Gaussian for downstream Bayesian filtering. Experiments show that this uncertainty-aware formulation achieves highly accurate localization and consistently lower median translation errors than state-of-the-art baselines across all evaluated confidence levels. Future work will focus on improving uncertainty calibration, particularly in the distribution tails, and translating improved pose uncertainty estimates into more consistent gains for downstream filtering. Additional directions include estimating covariance directly from correction correspondences, extending the evidential representation to open-set semantics. 

\bibliographystyle{IEEEtran}
\bibliography{references}

\end{document}

%% file: figures/fig1_overview.tex
\begin{tikzpicture}[
  font=\footnotesize\color{black},
  >={Stealth[length=2.3mm,width=1.9mm]},
  blk/.style={draw=black, fill=white, rounded corners=3pt, line width=0.55pt},
  ttl/.style={font=\footnotesize\bfseries\color{black}, anchor=north, align=center},
  olab/.style={font=\footnotesize\color{black}},
  tag/.style={font=\scriptsize\bfseries\color{white}, fill=black!85, rounded corners=1.5pt,
              inner sep=1.5pt, anchor=north west},
  img/.style={inner sep=0pt},
  flow/.style={->, line width=1.4pt, draw=black},
  bus/.style={->, line width=0.9pt, draw=black},
  rail/.style={line width=1.3pt, draw=outLn},
  inj/.style={->, line width=1.0pt, draw=outLn},
]
\def\RH{3.30}\def\BW{3.827}\def\IWD{3.72}
\def\cA{4.92}\def\cB{9.547}\def\cC{14.174}
\def\rF{0.00}\def\rC{4.10}
\def\IY{1.27}\def\TB{0.43}   
\coordinate (A) at (\cA+\BW/2, 0); \coordinate (B) at (\cB+\BW/2, 0); \coordinate (C) at (\cC+\BW/2, 0);

\draw[blk, fill=black!3, dashed] (0,\rF) rectangle (4.52, \rC+\RH);
\node[font=\footnotesize\bfseries, anchor=south west] at (0.02, \rC+\RH+0.02) {Offline: evidential mapping};
\foreach \i/\d in {2/0.26, 1/0.13, 0/0.00}{
  \node[img, draw=black, line width=0.35pt] (fr\i) at (2.12+\d, 6.42+\d)
    {\includegraphics[width=1.85cm]{fig1_blocks/chess_frame\i.png}};
}
\draw[flow, line width=1.1pt] (2.26,5.70) -- (2.26,5.43);
\node[ttl, font=\scriptsize\bfseries] at (2.26, 5.40) {Semantic 3DGS + EDL head};
\node[img, draw=black, line width=0.3pt] (osem) at (2.26, 4.00)
  {\includegraphics[width=4.29cm]{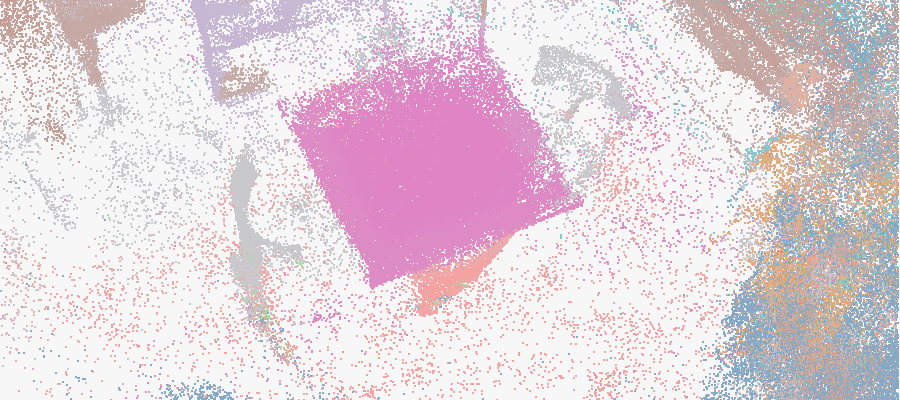}};
\draw[flow, line width=1.1pt] (2.26,2.97) -- (2.26,2.62);
\node[olab, anchor=west] at (2.38, 2.80) {$(\mathbf{b},u)$};
\node[ttl, font=\scriptsize\bfseries] at (2.26, 2.62) {Evidential map};
\node[img, draw=black, line width=0.3pt] (omap) at (2.26, 1.39)
  {\includegraphics[width=4.05cm]{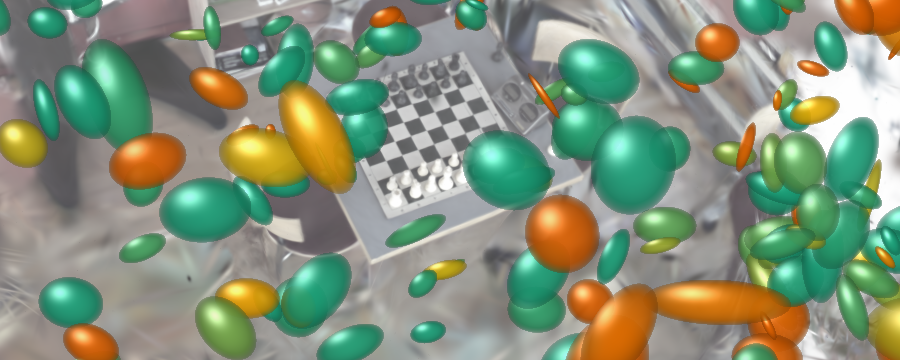}};
\shade[left color=uLow, right color=uHigh, middle color=uMid]
  ($(omap.south east)+(-1.05,0.10)$) rectangle ++(0.82,0.11);
\node[font=\scriptsize\bfseries\color{white}, anchor=east] at ($(omap.south east)+(-1.08,0.155)$) {$u$};
\node[olab, anchor=south] at (2.26, 0.06) {$\mathcal{G}_i=(\bm\mu_i,\bm\Sigma_i,f_i,\mathbf{p}_i,u_i)$};

\foreach \x in {\cA,\cB}{ \draw[blk] (\x,\rC) rectangle ++(\BW,\RH); }
\node[ttl, anchor=center] at ($(A)+(0,\rC+\RH-\TB)$) {Evidential query\\encoding};
\node[img] (qimg) at ($(A)+(0,\rC+\IY)$) {\includegraphics[width=\IWD cm]{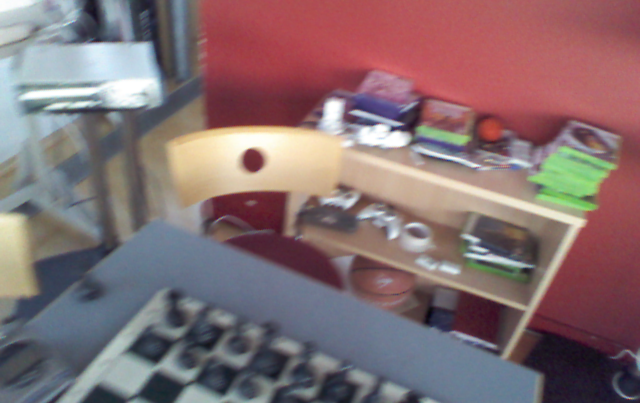}};
\node[tag] at (qimg.north west) {query $I_q$};
\node[ttl, anchor=center] at ($(B)+(0,\rC+\RH-\TB)$) {Vacuity-gated\\matching};
\node[img] (mimg) at ($(B)+(0,\rC+\IY)$) {\includegraphics[width=\IWD cm]{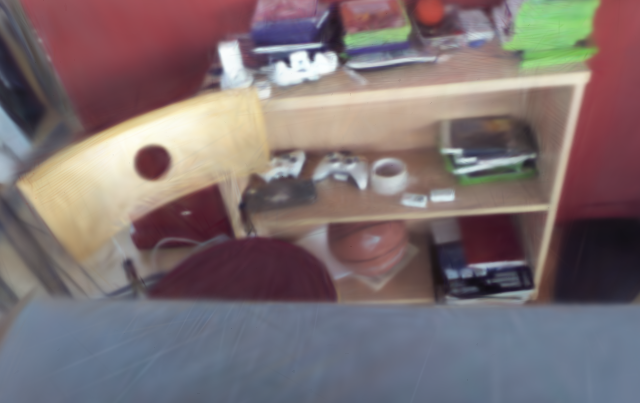}};
\node[tag] at (mimg.north west) {render at $T^0_k$};
\node[font=\scriptsize\bfseries, anchor=south] at ($(C)+(0,\rC+\IY+0.62)$) {top-$K'$ hypotheses};
\begin{scope}[shift={($(C)+(-0.93,\rC+\IY-0.42)$)}]
  \foreach \dx/\op in {0/1.00, 0.64/0.60, 1.24/0.32}{
    \begin{scope}[shift={(\dx,0)}, opacity=\op]
      \fill[poseC!22] (0,0.84) -- (0,0.10) -- (0.62,0.47) -- cycle;
      \draw[poseC, line width=0.8pt, line join=round] (0,0.84) -- (0,0.10) -- (0.62,0.47) -- cycle;
      \fill[poseC] (0.62,0.47) circle (1.2pt);
    \end{scope}
  }
  \node[font=\scriptsize\color{poseC!85!black}, anchor=north] (pi1) at (0.31,0.02) {$\tilde\pi_1$};
  \node[font=\scriptsize\color{poseC!65}, anchor=north] (pi2) at (0.95,0.02) {$\tilde\pi_2$};
  \node[font=\scriptsize\color{poseC!42}, anchor=north] (pi3) at (1.55,0.02) {$\tilde\pi_3$};
\end{scope}
\draw[flow] (\cA+\BW+0.03, \rC+\IY) -- node[olab, above=0.4mm] {$\{\mathcal{Q}_j\}$} (\cB-0.03, \rC+\IY);
\draw[flow] (\cB+\BW+0.03, \rC+\IY) -- node[olab, above=0.4mm] {$s_{ij}$} ($(C)+(-1.02,\rC+\IY)$);

\foreach \x in {\cB,\cC}{ \draw[blk] (\x,\rF) rectangle ++(\BW,\RH); }
\draw[blk, draw=poseC, line width=1.0pt] (\cA,\rF) rectangle ++(\BW,\RH);
\node[ttl, anchor=center] at ($(C)+(0,\rF+\RH-\TB)$) {Matching\\correction};
\node[img, draw=black, line width=0.4pt] (cm) at ($(C)+(0,\rF+1.40)$)
  {\includegraphics[width=3.62cm]{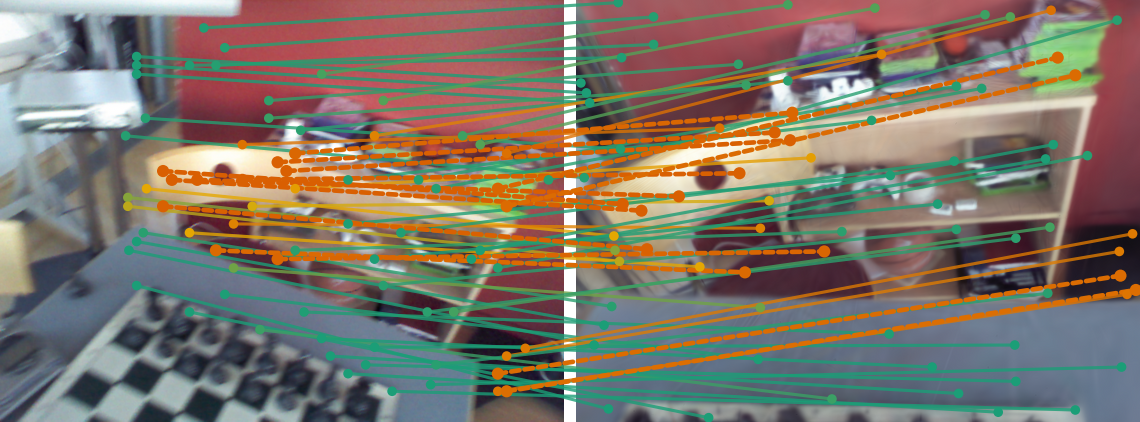}};
\draw[uLow, line width=0.9pt] ($(cm.south)+(-1.47,-0.20)$) -- ++(0.30,0)
  node[right=0.3mm, font=\scriptsize\bfseries\color{uLow!75!black}] {kept};
\draw[uHigh, line width=0.9pt, dash pattern=on 2pt off 1.5pt] ($(cm.south)+(-0.04,-0.20)$) -- ++(0.30,0)
  node[right=0.3mm, font=\scriptsize\bfseries\color{uHigh}] {gated out};
\node[ttl, anchor=center] at ($(B)+(0,\rF+\RH-\TB)$) {Vacuity-weighted\\refinement};
\node[img] (ur) at ($(B)+(-0.96,\rF+\IY)$) {\includegraphics[width=1.70cm]{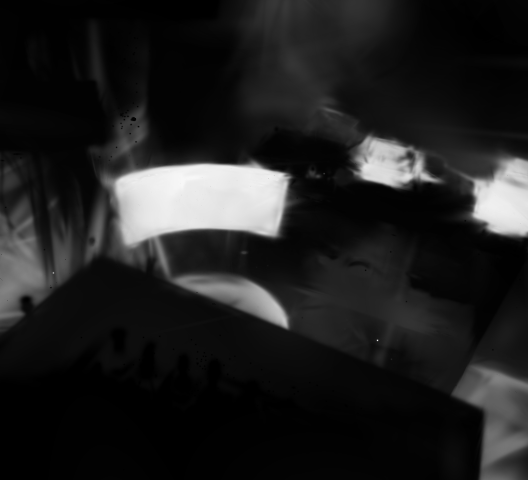}};
\node[img] (ww) at ($(B)+(0.96,\rF+\IY)$) {\includegraphics[width=1.70cm]{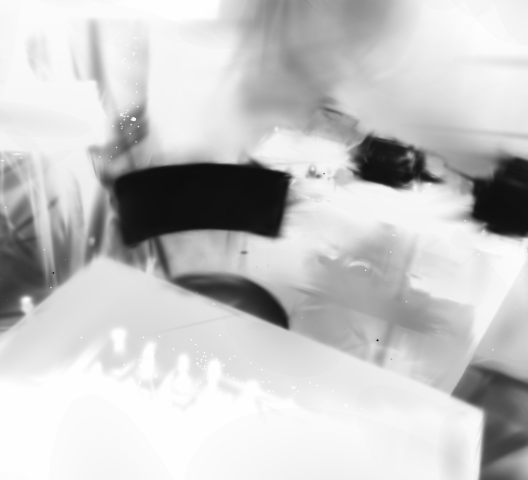}};
\node[tag] at (ur.north west) {$U_r$};
\node[tag] at (ww.north west) {$w$};
\draw[->, line width=0.9pt, draw=black] ($(ur.east)+(0.02,0)$) -- ($(ww.west)+(-0.02,0)$);
\node[ttl, anchor=center, color=poseC] at ($(A)+(0,\rF+\RH-\TB)$) {\color{poseC}Calibrated pose\\\color{poseC}posterior};
\node[img] (pimg) at ($(A)+(0,\rF+1.47)$) {\includegraphics[width=3.50cm]{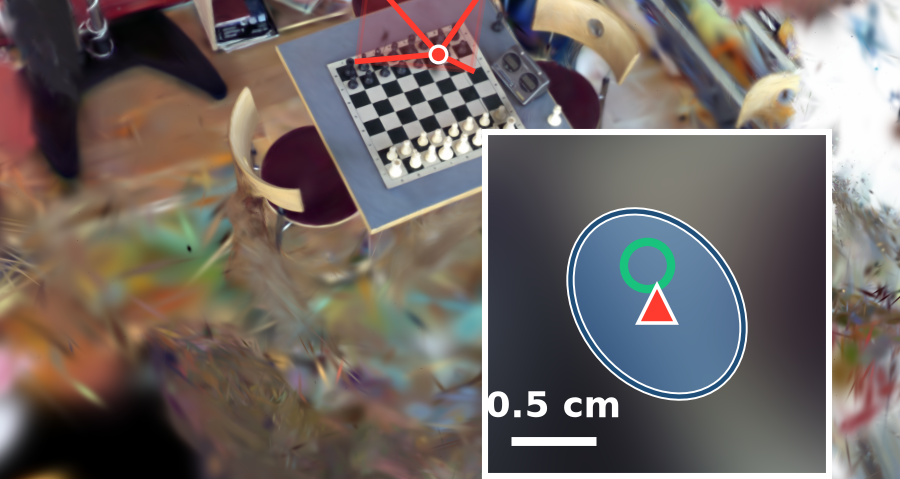}};
\node[olab, anchor=south] at ($(A)+(0,\rF+0.06)$) {$p(T\,|\,I_q,\mathcal{M})$};
\draw[flow] (\cC-0.03, \rF+\IY) -- node[olab, above=0.4mm] {$T'_k$} (\cB+\BW+0.03, \rF+\IY);
\draw[flow] (\cB-0.03, \rF+\IY) -- node[olab, above=0.4mm] {$\bm\xi^\star_k$} (\cA+\BW+0.03, \rF+\IY);

\draw[flow] ($(C)+(0,\rC+\IY-0.86)$) -- node[olab, right=0.6mm] {$\{(T^0_k,\tilde\pi_k)\}$} ($(C)+(0,\rF+\RH+0.03)$);
\draw[bus, dashed] (4.42,4.60) -- (\cA-0.03,4.60);
\def\by{3.70}
\draw[line width=0.9pt, draw=black] (omap.east) -- (4.72, 1.39) -- (4.72,\by) -- ($(C)+(-0.70,\by)$);
\node[fill=white, inner sep=1pt] at (5.85,\by) {$\mathcal{M}=\{\mathcal{G}_i\}$};
\draw[bus] ($(B)+(-0.30,\by)$) -- ($(B)+(-0.30,\rC-0.03)$);
\draw[bus] ($(B)+(0.30,\by)$) -- ($(B)+(0.30,\rF+\RH+0.03)$);
\draw[bus] ($(C)+(-0.70,\by)$) -- ($(C)+(-0.70,\rF+\RH+0.03)$);

\def\ry{-0.46}
\draw[rail] (2.26,0) -- (2.26,\ry) -- ($(C)+(0.70,\ry)$);
\foreach \P/\lab in {A/calibrate ($\tau$), B/weight ($U_r$), C/gate ($\bar U_r\!\le\!u_{\max}$)}{
  \draw[inj] ($(\P)+(0.70,\ry)$) -- ($(\P)+(0.70,-0.02)$);
  \node[font=\scriptsize\bfseries\color{outLn!80!black}, anchor=south east] at ($(\P)+(0.62,\ry+0.02)$) {\lab};
}
\node[font=\scriptsize\color{outLn!80!black}, anchor=north west]
  at (2.33,\ry-0.04) {one evidential channel};

\foreach \n in {fr0,fr1,fr2,osem,omap,qimg,mimg,ur,ww,pimg,cm}{
  \path (\n.south west); \pgfgetlastxy{\ax}{\ay}
  \path (\n.north east); \pgfgetlastxy{\bx}{\by}
  \typeout{BBOX \n\space\ax\space\ay\space\bx\space\by}
}
\path (current bounding box.south west); \pgfgetlastxy{\ax}{\ay}
\path (current bounding box.north east); \pgfgetlastxy{\bx}{\by}
\typeout{PICBOX \ax\space\ay\space\bx\space\by}
\end{tikzpicture}